\pdfoutput=1 % tells arXiv to build with pdfLaTeX

\documentclass[letterpaper, 10 pt, journal, twoside]{IEEEtran}  % Use this command for final RAL version

\IEEEoverridecommandlockouts                              % This command is only needed if
\makeatletter
\def\section{\@startsection{section}{1}{\z@}{2.2ex}%
{0.5ex}{\normalfont\normalsize\centering\scshape}}%
\def\subsection{\@startsection{subsection}{2}{\z@}{2.5ex}%
{0.5ex}{\normalfont\normalsize\itshape}}%
\makeatother

\usepackage{amsmath,amsfonts}

\usepackage{array}
\usepackage{booktabs}
\usepackage{multirow}
\usepackage{makecell}
\usepackage{threeparttable}
\usepackage{tabularx}

\usepackage{graphicx}
\usepackage{textcomp}
\usepackage{url}
\usepackage[T1,OT1]{fontenc} % OT1 stays the default; T1 only for \dataUrl
\DeclareUrlCommand\dataUrl{} % T1 has a real underscore glyph, so PDF viewers keep it in the link
\usepackage{verbatim}
\usepackage{xcolor}

\usepackage{float}
\usepackage{stfloats}

\usepackage{cite}

\usepackage[nameinlink]{cleveref}

\crefname{figure}{Fig.}{Figs.}
\Crefname{figure}{Fig.}{Figs.}
\crefname{table}{Table}{Tables}
\Crefname{table}{Table}{Tables}

\renewcommand{\IEEEPARstartWORDCAPSTYLE}{\relax}
\begin{document}

% v10 (arXiv): text matched to the IEEE published version (title, first-page footnotes, index terms, run-in headings, references)
\title{Learning LiDAR-Derived Tree Geometry From RGB-D Toward Leaf Area Estimation}

\author{Freddy Sikouonmeu, Manuela Zude-Sasse, Dominique Courault, Nikos Tsoulias, Marco Bignardi,
Andr\'e Chanzy, Marina M.-C. H\"ohne, and Martin Atzmueller%
\thanks{Received 15 June 2026; accepted 24 October 2026. Date of publication 17 November 2026; date of current version 2 December 2026. This letter was recommended for publication by Associate Editor H. I. Son and Editor H. Moon upon evaluation of the reviewers' comments. This work was supported in part by the German Federal Ministry of Research, Technology and Space (BMFTR) under Grant 01DH21016 as part of the IRRIWELL project through the PRIMA program, and in part by the Lower Saxony Ministry of Science and Culture (MWK) through the \textit{zukunft.niedersachsen} program of the Volkswagen Foundation under Grant ZN4072. (Corresponding author: Freddy Sikouonmeu.)}%
\thanks{Freddy Sikouonmeu is with the Joint Lab Artificial Intelligence and Data Science, Osnabr\"uck University, 49084 Osnabr\"uck, Germany, and also with the Leibniz Institute for Agricultural Engineering and Bioeconomy (ATB), 14469 Potsdam, Germany (e-mail: freddy.sikouonmeu@uni-osnabrueck.de).}%
\thanks{Manuela Zude-Sasse, Nikos Tsoulias, and Marco Bignardi are with the Leibniz Institute for Agricultural Engineering and Bioeconomy (ATB), 14469 Potsdam, Germany (e-mail: mzude@atb-potsdam.de).}%
\thanks{Dominique Courault and Andr\'e Chanzy are with UMR INRAE-Avignon University EMMAH, 84914 Avignon, France (e-mail: dominique.courault@inrae.fr; andre.chanzy@inrae.fr).}%
\thanks{Marina M.-C. H\"ohne is with the Leibniz Institute for Agricultural Engineering and Bioeconomy (ATB), 14469 Potsdam, Germany, and also with the Institute of Computer Science, University of Potsdam, 14469 Potsdam, Germany (e-mail: mhoehne@atb-potsdam.de).}%
\thanks{Martin Atzmueller is with the Joint Lab Artificial Intelligence and Data Science, Osnabr\"uck University, 49084 Osnabr\"uck, Germany, and also with the Research Department of Cooperative and Autonomous Systems (CAS), German Research Center for Artificial Intelligence (DFKI), 49084 Osnabrueck, Germany (e-mail: martin.atzmueller@uni-osnabrueck.de).}%
\thanks{Code is available at \protect\dataUrl{https://github.com/sik2017/MVDesc-Net}. The dataset is available at \protect\dataUrl{https://huggingface.co/datasets/ATB-Potsdam/IRRIWELL_LA}}%
\thanks{Digital Object Identifier 10.1109/LRA.2026.3754361}%
\thanks{\copyright~2026 The Authors. This work is licensed under a Creative Commons Attribution 4.0 License. For more information, see \protect\url{https://creativecommons.org/licenses/by/4.0/}}
}

% Use only for final RAL version.

% Paper headers
\markboth{IEEE Robotics and Automation Letters. Preprint Version. Accepted November, 2026}
{Sikouonmeu \MakeLowercase{\textit{et al.}}: Learning LiDAR-Derived Tree Geometry From RGB-D Toward Leaf Area Estimation}
% Use only for final RAL version

\maketitle
% \thispagestyle{empty}  % Comment or remove these lines for final RAL version.
% \pagestyle{empty}

%%%%%%%%%%%%%%%%%%%%%%%%%%%%%%%%%%%%%%%%%%%%%%%%%%%%%%%%%%%%%%%%%%%%%%%%%%%%%%%%
\begin{abstract}
\boldmath % math in the bold abstract (H, PA, VCV, rho) set in bold too
Leaf area (LA) is a key canopy trait related to plant growth and physiological activity, making its estimation important for robotics and automation in agriculture and forestry. Acquiring reference tree-level LA requires defoliation and manual measurement, constraining ground-truth to a small number of plants. LiDAR enables non-destructive extraction of geometric canopy descriptors that serve as effective LA proxies for trees, yet their acquisition demands complex 3D reconstruction pipelines and costly specialized hardware, constraining practical field deployment. Image and RGB-D sensors provide low-cost alternatives, but direct canopy descriptor extraction is challenging due to occlusion and incomplete depth. We bridge this gap through cross-modal supervision: LiDAR-derived descriptors serve as training targets, shifting LiDAR from an inference-time sensor to a training-time supervisor, while retaining the interpretable geometric link to LA. We propose \textbf{MVDesc-Net}, a multi-view cross-modal framework predicting LiDAR-derived descriptors from RGB-D, and introduce \textbf{Irriwell}, a multimodal apple-orchard dataset collected over three years under real orchard conditions. At 905\,nm, MVDesc-Net predicts LiDAR-derived descriptors with Spearman rank correlations of $\rho = 0.721$, $0.923$, and $0.958$ for canopy height ($\mathit{H}$), projected canopy area ($\mathit{PA}$), and voxel canopy volume ($\mathit{VCV}$), respectively. Downstream LA estimation yields $\rho$ of 0.891, 0.624, and 0.867 for $\mathit{H}$, $\mathit{PA}$, and $\mathit{VCV}$, respectively, with absolute errors competitive with the LiDAR-derived baseline, providing within-orchard evidence of LiDAR-to-RGB-D structural transfer.
\end{abstract}

% Keywords appear just beneath the abstract. Use only for final RAL version.

\IEEEpeerreviewmaketitle

%%%%%%%%%%%%%%%%%%%%%%%%%%%%%%%%%%%%%%%%%%%%%%%%%%%%%%%%%%%%%%%%%%%%%%%%%%%%%%%%
\section{Introduction}
\IEEEPARstart{L}{eaves} are sites of carbon accumulation in plants, and their total surface area aggregated at the tree level, referred to as tree-level leaf area (LA, m$^2$), provides valuable information about physiological processes such as photosynthesis and transpiration. LA is also an important canopy parameter in various crop management processes such as plant protection or foliar fertilizer application. However, obtaining accurate ground-truth LA measurements for individual trees remains challenging. Reference measurements typically require partial or complete defoliation followed by labor-intensive leaf-level measurement~\cite{cho2007estimation}, making data acquisition costly and destructive. These drawbacks lead to limited availability of tree-level LA reference datasets and have constrained the development and evaluation of data-driven approaches for LA estimation. Existing tree-level LA datasets either operate at the leaf level~\cite{yang2024dataset} or 
at remote-sensing resolution~\cite{myneni2021modis}, leaving the individual-tree canopy scale largely uncovered.

LiDAR-based methods have emerged as a promising non-destructive approach by exploiting the relationship between tree canopy geometry and LA, with applications in canopy monitoring for agricultural robotics~\cite{murcia2026beam}, vegetative growth monitoring of strawberry plants~\cite{saha2022estimation}, irrigation management~\cite{nie2022assimilation}, and fruit-bearing capacity assessment in apple production~\cite{penzel2020carbon}.

LiDAR-obtained dense three-dimensional (3D) point clouds can be processed to derive this relationship through tree-level geometric descriptors. Canopy height, projected area, and volume have been commonly used as LA predictors~\cite{sanz2018lidar,saha2022estimation}. However, such extraction involves complex point-cloud processing and explicit 3D reconstruction. The specialized acquisition pipeline, operational deployment complexity, and sensor cost limit the scalability and feasibility of LiDAR-based descriptor extraction in robotic orchard applications.

Low-cost image and RGB-D cameras offer an attractive alternative to LiDAR, capturing texture and canopy geometry from color or depth observations. However, existing approaches typically recover plant structure through explicit 3D reconstruction~\cite{giang2024sweet,guan2020modeling}, while supervised LA estimation additionally depends on scarce, destructively measured reference data, limiting scalability under field conditions.

Cross-modal learning provides a potential mechanism for bridging this gap: LiDAR-derived geometric information has been used to supervise image-based models for building-height and canopy-height estimation~\cite{liu2020im2elevation,campbell2025deep}, but these approaches target individual structural quantities and do not address whether multiple complementary geometric descriptors for LA estimation can be jointly recovered from ground-level multi-view RGB-D. This raises a central question: can learned LiDAR-derived geometric descriptors from low-cost RGB-D sensing take over LiDAR's inference-time role for geometric descriptor extraction, while preserving their utility for tree-level LA estimation?

To address this question, we propose \textbf{MVDesc-Net}, a multi-view cross-modal
framework that learns LiDAR-derived geometric descriptors from RGB-D observations
via cross-modal supervision, repurposing LiDAR as a training-time supervisor. The
predicted descriptors are used for downstream LA estimation, calibrated on
destructively measured reference-tree LA, with subsequent estimation proceeding
non-destructively.

Our main contributions are:
\begin{itemize}
\item \textbf{Irriwell dataset.} We introduce Irriwell, a tree-level multimodal dataset collected over three years, capturing ground-level RGB-D, mobile terrestrial LiDAR scans (905 and 660\,nm), weather, satellite, and destructively measured LA ground-truth. The dataset and code are publicly released.
\item \textbf{MVDesc-Net.} We propose MVDesc-Net, a multi-view cross-modal framework that predicts LA-relevant LiDAR geometric descriptors from RGB-D, using LiDAR supervision during training and RGB-D at inference.
\item \textbf{LA estimation.} We evaluate LiDAR-derived descriptors
as LA predictors and show that RGB-D-predicted descriptors retain
sufficient geometric fidelity for downstream LA estimation, with
absolute errors competitive with the LiDAR-derived baseline.
\end{itemize}

\section{Related Work}

\subsection{LiDAR-Based LA Estimation}
LiDAR has been widely investigated for non-destructive LA estimation, mostly by means of terrestrial mobile scanning, with approaches relating structural measurements extracted from point clouds to LA. Grid-based aggregation resulted in $R^2=0.86$~\cite{gu2022innovative}, while with vertical canopy partitioning, an $R^2=0.88$ was reported in apple trees~\cite{berk2020digital}. With foliage-filtered LiDAR point counts in apple trees, $R^2=0.92$ was reported using destructive calibration~\cite{tsoulias2022effects}. However, the number of points is affected by sensor settings, causing the need for destructive calibration for each scanning velocity, frequency, angular resolution, as well as the distance between the sensor and object.

Geometric descriptors provide a more explicit representation of canopy dimensions and spatial extent. Using projected canopy area and volume, LA estimation in fruit trees was reported with $R^2=0.88$ and $R^2=0.85$, respectively~\cite{sanz2018lidar}. Similarly, high accuracy was reported using volume, height, and projected canopy area in strawberry plants~\cite{saha2022estimation}. More recently, total LA was estimated using point-cloud reduction and the total area of the reconstructed resolution grid~\cite{li2025total}. These studies establish canopy geometry as an informative intermediate representation for LA estimation. However, \mbox{obtaining} such representations requires LiDAR acquisition and point-cloud processing, limiting feasibility.

\subsection{Image- and RGB-D-Based LA Estimation}
RGB-D sensors offer a lower-cost alternative to LiDAR, capturing texture, color, and depth. Multi-view RGB-D observations combined with semantic segmentation have been used to reconstruct 3D plant structure for LA estimation, resulting in $R^2=0.98$~\cite{giang2024sweet}. Geometric characteristics such as canopy height, projected canopy area, and volume have been shown to predict LA in strawberry plants with $R^2=0.79$~\cite{guan2020modeling}, with similar descriptor-to-LA relationships reported for tomato~\cite{usenko2025using}. Voxel-based representations have been explored to incorporate internal canopy structure and density~\cite{teng2026voxel}. These approaches confirm that image and RGB-D observations encode plant-geometric information, but commonly recover it through explicit 3D reconstruction.

Deep learning has been applied to estimate LA directly from image inputs without explicit geometric reconstruction~\cite{zheng2022deep}; UAV-based multi-modal
fusion has similarly been explored for LA inversion in citrus~\cite{lu2023inversion}. However, these previous studies treat LA as a black-box target, discarding the interpretable geometric link that LiDAR-based methods exploit. 

\subsection{Cross-Modal Supervision}
Cross-modal supervision uses one modality's information to provide training signals for another. LiDAR-derived geometric information has been used to supervise image-based models for building-height estimation~\cite{liu2020im2elevation,karatsiolis2021img2ndsm} and forest crown delineation~\cite{so2025direct}. LiDAR-derived canopy height models have been used as pseudo-labels to supervise
an RGB-NIR network for broad-scale woodland structural mapping~\cite{campbell2025deep}, demonstrating structural transfer for downstream tasks. These works targeted individual structural quantities and do not address joint multi-descriptor learning from ground-level multi-view RGB-D for downstream LA estimation.

\section{The Irriwell Dataset}
\subsection{Overview}
\begin{figure}[!t]
\vspace{8pt}
    \centering
    \includegraphics[width=0.90\columnwidth]{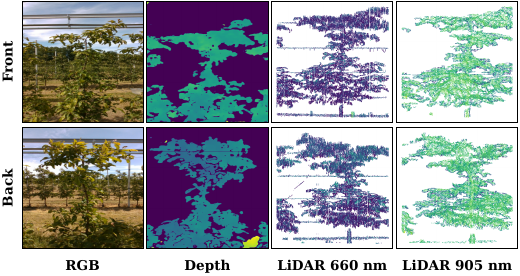}
    \caption{Example Irriwell RGB, depth, and LiDAR observations at 660 and 905\,nm. The top and bottom rows show the front and back sides, respectively, with representative RGB-D and LiDAR views for each side.}
    \label{fig:multimodal_data}
\end{figure}

We provide the Irriwell dataset, a multimodal apple-tree dataset for non-destructive LA estimation under real orchard conditions (\Cref{fig:multimodal_data}). It covers 142 physical trees yielding 1,284 multimodal observations across campaigns conducted over three years (2021--2023), covering two canopy architectures (slender spindle and bi-tree). Slender spindle trees have a single central leader, while bi-trees have a Y-shaped bifurcating main stem, producing systematically smaller canopy dimensions. Ground-truth LA was obtained through the complete defoliation of ten trees. All detached leaves were individually measured to compute total one-sided leaf area per tree (m$^2$). The dataset contains 51,360 RGB-D frame pairs and 2,568 LiDAR scans per wavelength (\Cref{tab:dataset_overview_ieee}). Weather data and satellite imagery are included for future analyses, but not used in the present work.

\begin{table}[!t]
\vspace{8pt}
\centering
\scriptsize
\begin{threeparttable}
\caption{Irriwell Dataset: Orchard Overview and Sensor Settings}
\label{tab:dataset_overview_ieee}
\setlength{\tabcolsep}{4pt}
\begin{tabular}{ll}
\toprule
\textbf{Property} & \textbf{Value} \\
\midrule
\multicolumn{2}{l}{\textit{Orchard and study design}} \\
\midrule
Physical trees          & 142 \\
Tree observations       & 1,284 \\
Tree blocks (sites)     & 14 \\
Canopy architecture& Slender spindle, Bi-tree \\
Measuring period& 2021--2023 \\
Defoliated reference trees & 10 \\
\midrule
\multicolumn{2}{l}{\textit{RGB-D sensor}} \\
\midrule
Resolution              & 720$\times$1280\,px \\
Views per observation   & 40 (20 front + 20 back)\\
Acquisition rate        & 1.5 / 6 / 15\,Hz \\
Pixel attributes        & Red, Green, Blue, Depth \\
\midrule
\multicolumn{2}{l}{\textit{LiDAR sensors}} \\
\midrule
905 nm emission& LMS-511 / LRS4000\\
660 nm emission& OMD10M-R2000-B23-V1V1D\\
Scans per observation   & 2 (1 front + 1 back) \\
Acquisition rate        & 10 / 12.5 / 25\,Hz\\
Point attributes        & $x$, $y$, $z$, intensity \\
\bottomrule
\end{tabular}
\end{threeparttable}
\vspace{6pt}
\end{table}
\begin{figure}[!t]
\vspace{5pt}
    \centering
    \includegraphics[width=0.9\columnwidth]{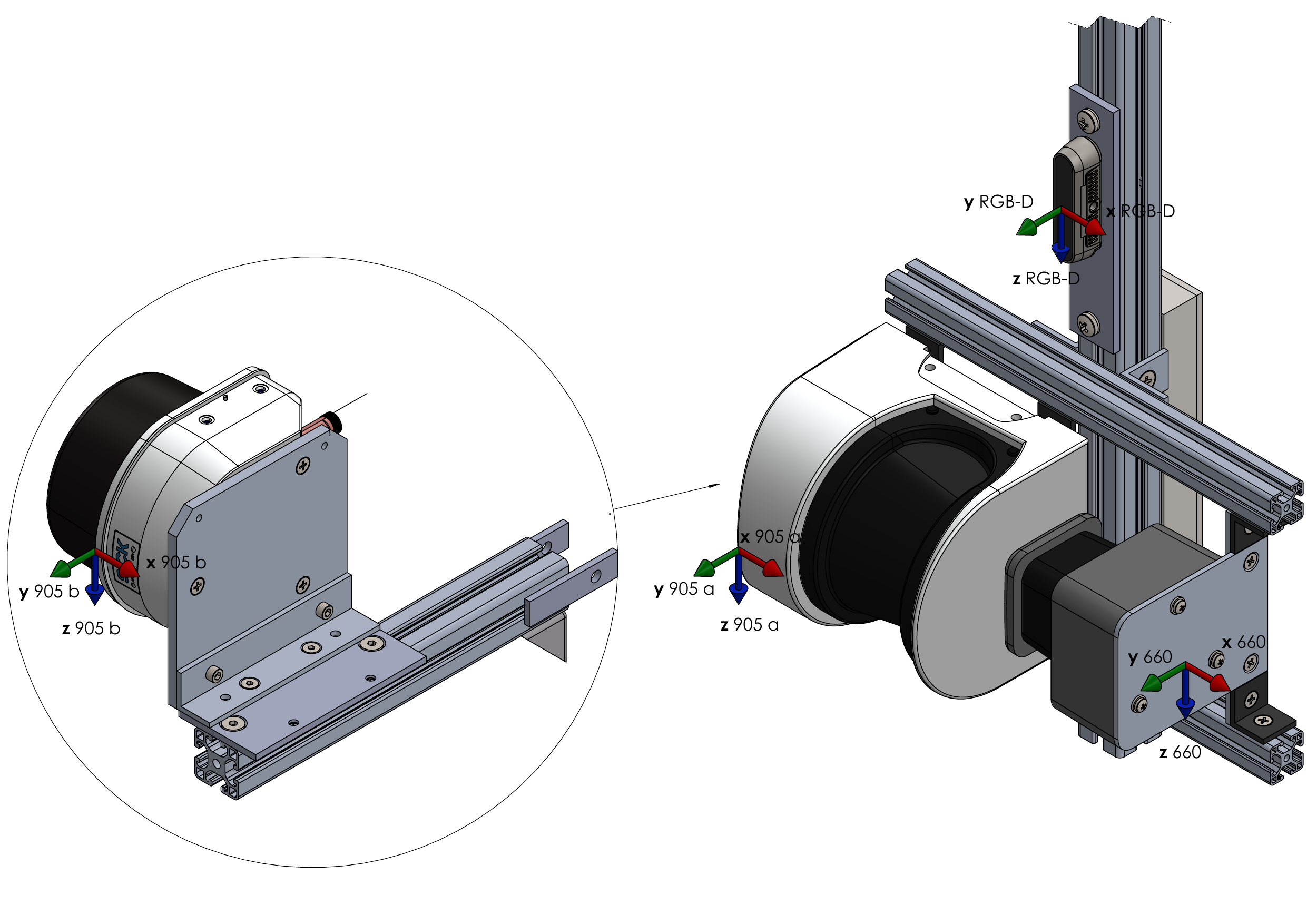}
    \caption{Multimodal sensor setup with two LiDAR sensors and an RGB-D camera.}
    \label{fig:sensor_setup}
\vspace{5pt}
\end{figure}
Data were collected using a terrestrial sensing platform (\Cref{fig:sensor_setup}) equipped with two LiDAR sensors, one emitting at 905 nm (LMS-511/LRS4000, Sick AG, Düsseldorf, Germany) and one unit emitting at 660\,nm (OMD10M-R2000-B23-V1V1D, Pepperl + Fuchs GmbH, Mannheim, Germany), and an RGB-D camera (D435, RealSense, USA). Per tree, one LiDAR scan at each wavelength and 20 synchronized RGB-D views were captured, each from the front and back sides, acquired during bidirectional movement along the orchard row.

    \begin{figure*}[!t]
    \vspace{5pt}
        \centering
        \includegraphics[width=\textwidth,height=10cm,keepaspectratio]{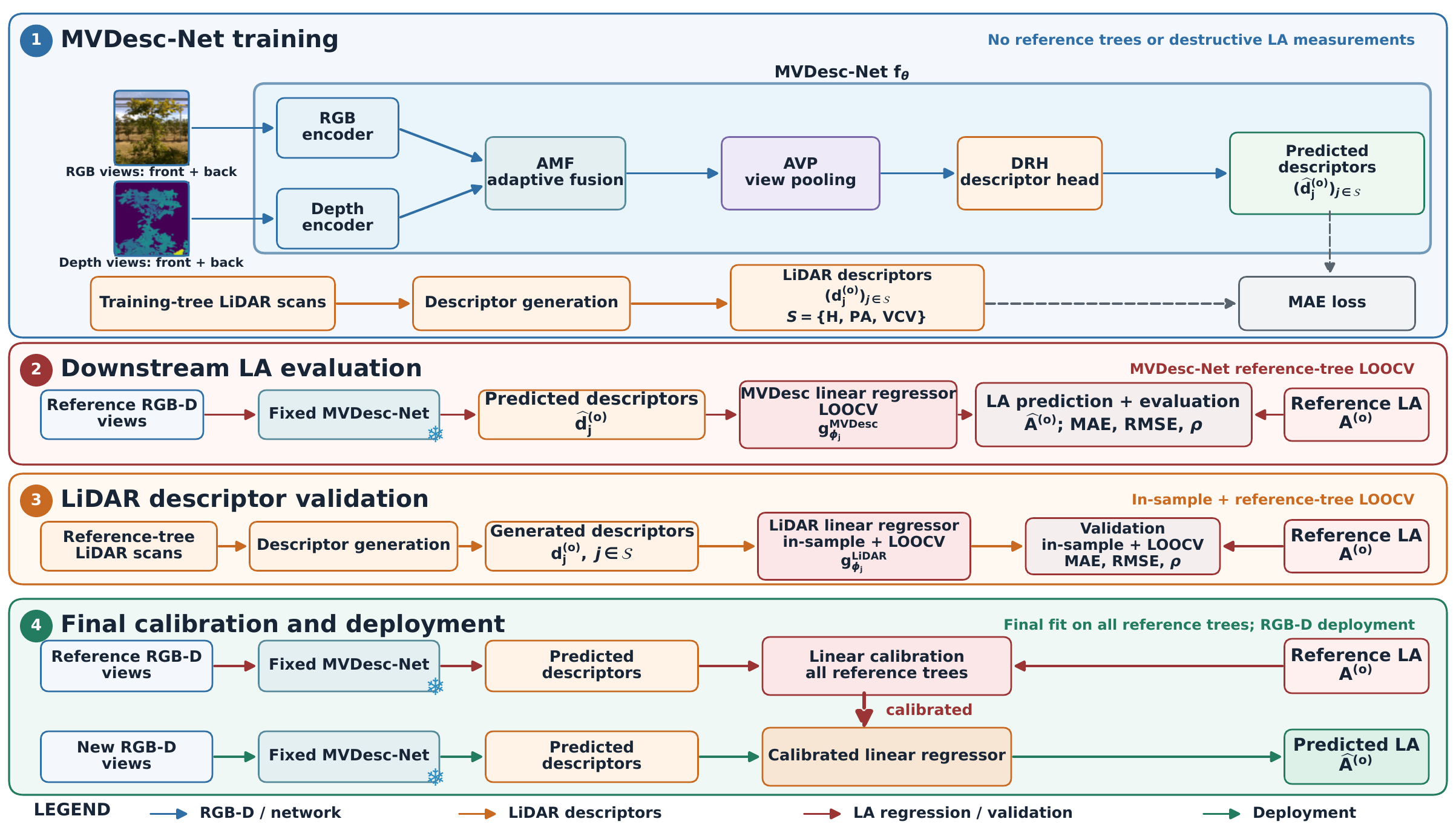}

\caption{MVDesc-Net training, evaluation, and deployment. (1) LiDAR-derived canopy height ($\mathit{H}$, m), projected canopy area ($\mathit{PA}$, m$^2$), and voxel canopy volume ($\mathit{VCV}$, m$^3$) supervise descriptor prediction from non-reference RGB-D observations. (2) Predicted descriptors feed separate linear LA (m$^2$) regressors evaluated under LOOCV on ten reference trees. (3) LiDAR-derived descriptors are assessed using in-sample metrics and descriptor-specific LA regressors under LOOCV. (4) For deployment, regressors are calibrated on predicted descriptors and measured LA from all reference trees.}
        \label{fig:architecture}
    \end{figure*}
\section{Methodology}
\subsection{Task Definition}
\label{sec:task_def}

\textbf{\textit{Conventional LiDAR-based formulation:}}
A standard descriptor-based LiDAR approach estimates LA by first
extracting geometric descriptors from a reconstructed 3D point cloud
and then calibrating a statistical model between those descriptors and
measured LA. For a tree observation $o \in \mathcal{O}$, let
$c^{(o)}$ denote its LiDAR point cloud, and let $\mathcal{S}$ be the
set of geometric descriptors with $D=|\mathcal{S}|$. Descriptors are
computed as
\begin{equation}
  \mathbf{d}^{(o)} = \bigl(P_j\bigl(c^{(o)}\bigr)\bigr)_{j \in \mathcal{S}}
  \,.
  \label{eq:descriptor_extract}
\end{equation}

The operator $P_j$ extracts the geometric property for descriptor $j$.
A univariate linear regressor maps each descriptor to LA:
\begin{equation}
  \hat{A}^{(o)}_j
    = g_{\phi_j}^{\mathrm{LiDAR}}\!\bigl(d_j^{(o)}\bigr)
    = a_j\,d_j^{(o)} + b_j, \quad j \in \mathcal{S},
  \label{eq:linear_reg}
\end{equation}
with parameters $(a_j, b_j)$ fitted to reference-tree measurements.
Separate univariate models are used per descriptor to preserve
physical interpretability; given the small reference set, they also
avoid the overfitting that multivariate calibration would introduce.
The LiDAR-based regressor $g_{\phi_j}^{\mathrm{LiDAR}}$ serves as
the descriptor-based baseline in this study. Although effective, this
approach requires LiDAR acquisition and complex point-cloud processing
at inference.

\textbf{\textit{Proposed cross-modal formulation:}}
In the proposed approach, the model learns LiDAR-derived geometric
descriptors from multi-view RGB-D observations. We build on the $D=3$
descriptors established in the LiDAR-based LA estimation literature: canopy height ($\mathit{H}$), projected canopy area ($\mathit{PA}$), and voxel canopy volume ($\mathit{VCV}$)~\cite{sanz2018lidar,saha2022estimation}, which capture
complementary aspects of canopy structure, with $\mathcal{S} = \{\mathit{H},\,\mathit{PA},\,\mathit{VCV}\}$ as defined above. 
These serve as supervisory targets obtained from the LiDAR acquisitions. For each LiDAR view-side point cloud $c_v^{(o)}$, descriptors are
extracted following~\eqref{eq:descriptor_extract} and aggregated:
\begin{equation}
  \mathbf{d}_v^{(o)} = \bigl(P_j\bigl(c_v^{(o)}\bigr)\bigr)_{j \in \mathcal{S}},
  \quad
  \mathbf{d}^{(o)} = \mathrm{agg}\!\bigl(
    \mathbf{d}_{\mathrm{front}}^{(o)},\,
    \mathbf{d}_{\mathrm{back}}^{(o)}\bigr),
\end{equation}
where $\mathrm{agg}(\cdot,\cdot)$ denotes component-wise maximum
across view sides. The descriptor vector
$\mathbf{d}^{(o)}=(d_j^{(o)})_{j\in\mathcal{S}}\in\mathbb{R}^D$
serves as the supervisory target for MVDesc-Net $f_\theta$, which
predicts $\hat{\mathbf{d}}^{(o)}=f_\theta(x^{(o)})\in\mathbb{R}^D$
from the multi-view RGB-D observation $x^{(o)}$ by minimizing
\begin{equation}
  \theta^{*} = \arg\min_{\theta}
  \sum_{o \in \mathcal{O}_{\mathrm{train}}}
  \ell\!\left(f_{\theta}\!\left(x^{(o)}\right),\,
  \mathbf{d}^{(o)}\right).
\end{equation}

\textbf{\textit{Downstream LA estimation:}}
The predicted geometric descriptors are evaluated through downstream
LA estimation on the reference trees. For each descriptor
$j \in \mathcal{S}$, a univariate linear regressor
\begin{equation}
  \hat{A}^{(o)}_j
    = g_{\phi_j}^{\mathrm{MVDesc}}\!\bigl(\hat{d}_j^{(o)}\bigr)
    = a_j\,\hat{d}_j^{(o)} + b_j,
\end{equation}
sharing the linear form of~\eqref{eq:linear_reg}, is fitted to
MVDesc-Net-predicted descriptors
$\hat{d}_j^{(o)}=\bigl[f_\theta(x^{(o)})\bigr]_j$.
The LiDAR regressor $g_{\phi_j}^{\mathrm{LiDAR}}$ defined in~\eqref{eq:linear_reg}
is used for comparison only; at deployment, only
$g_{\phi_j}^{\mathrm{MVDesc}}$ and RGB-D observations are required.
Parameters $(a_j,\,b_j)$ are fitted by ordinary least squares under
leave-one-out cross-validation (LOOCV) on the reference-tree set~$\mathcal{R}$.

    \subsection{MVDesc-Net Architecture}
        The proposed MVDesc-Net architecture (\Cref{fig:architecture}) comprises a multi-branch network that estimates LiDAR-derived geometric tree descriptors from multi-view RGB-D observations. During training, LiDAR-derived descriptors serve as supervisory signals: RGB-D features are extracted and optimized to predict these geometric targets. At inference, the model takes only RGB-D inputs.

        The model fuses information from two complementary sensing modalities, RGB and depth, through the Adaptive Modality Fusion (AMF) module, which learns channel-wise weighting of each modality's contribution. Features from multiple RGB-D views are subsequently integrated using Attention-based View Pooling (AVP), which assigns learned attention weights to each viewpoint and produces a robust tree-level representation. The resulting representation is passed to the Descriptor Regression Head (DRH), which predicts the LiDAR-derived geometric descriptors used as downstream LA proxies.

        \textbf{\textit{Modality Encoder:}}
        MVDesc-Net relies on an RGB encoder for texture-rich features and an optional depth encoder for complementary geometric information, producing per-view embeddings for each modality.
        
        \textbf{\textit{Adaptive Modality Fusion (AMF):}}
        AMF fuses RGB and depth embeddings via $\mathbf{f}_{\mathrm{AMF}} = \boldsymbol{\alpha} \odot \mathbf{f}_{\mathrm{RGB}}
+ (\mathbf{1}{-}\boldsymbol{\alpha}) \odot \mathbf{f}_D$, where $\boldsymbol{\alpha}\in[0,1]^C$ is a channel-wise gate learned from the concatenated embeddings through a sigmoid-activated linear projection. When depth is uninformative, $\alpha \to 1$ and AMF reduces to the RGB embedding.

        \textbf{\textit{Attention-based View Pooling (AVP):}}
        Fused view-level embeddings from multiple RGB-D viewpoints are aggregated via learned attention weights, emphasizing informative viewpoints. 

        \textbf{\textit{Descriptor Regression Head (DRH):}}
        The aggregated tree-level representation is passed to the DRH, which predicts $\hat{\mathbf{d}}^{(o)} \in \mathbb{R}^{D}$ in a multi-task setting, where $D = |\mathcal{S}|$ is the number of descriptors. Task-specific weighting balances prediction tasks during training. Results are reported separately for each wavelength.

    \subsection{Training Details}
    The RGB encoder uses ImageNet-pretrained weights, and remaining components are randomly initialized. Training uses AdamW ($\mathrm{lr}=10^{-3}$, weight decay $10^{-2}$, cosine annealing over 100 epochs to $10^{-6}$). Training minimizes a multi-task uncertainty-weighted mean absolute error (MAE) loss~\cite{kendall2018multi}. Multimodal dropout (probability 0.1 per modality) is applied during training~\cite{neverova2015moddrop}.

    \subsection{Implementation Details} 
    The RGB encoder is a ResNet-18 backbone and the depth encoder is a seven-layer convolutional neural network (CNN)~\cite{gupta2014learning}. RGB images are resized to $224 \times 224$ pixels and normalized using ImageNet statistics. The depth branch uses an $n$-channel input ($n \leq 3$) comprising normalized depth, vegetation masks, and relative height maps. Depth maps are clipped to $[0.2,3]$\,m, normalized, and resized to match RGB resolution. The DRH is a two-layer multilayer perceptron (MLP) with hidden dimension 256. LiDAR point clouds undergo statistical outlier removal, radius filtering, ground segmentation~\cite{zhang2016easy}, and voxel downsampling, then are centered in $x$-$y$ and height-normalized before descriptor extraction. Descriptor parameterization was fixed on the non-reference training trees ($n=132$) by checking that each resolution yields stable, non-degenerate descriptor estimates across the full orchard scan; no LA labels were used in this selection:
    $\mathit{H}$ is the 95th-percentile canopy height (m), $\mathit{PA}$ the projected
    canopy area in the XZ plane at 0.01\,m raster resolution (m$^{2}$),
    and $\mathit{VCV}$ the voxel canopy volume at 0.07\,m resolution (m$^{3}$).  Front and back view-side descriptors are aggregated by 
component-wise maximum before serving as supervisory targets. The framework is implemented in Python~3.9 (PyTorch~2.4\,/\,PyTorch Lightning~2.6) on a single NVIDIA H100 GPU.

\section{Experimental Protocol}

The ten destructively sampled reference trees are excluded from MVDesc-Net
training: they serve as the LOOCV calibration set (Stage~2) and as the
evaluation set for descriptor validation (Stage~3); see \Cref{fig:architecture}.
The remaining 132 non-reference trees are used for MVDesc-Net training and
configuration selection. Thirty-five configurations differing in input modality,
depth channels, fusion strategy, and view aggregation are evaluated at 905\,nm
and 660\,nm; the optimal configuration is identified separately per wavelength
by 5-fold cross-validation descriptor prediction performance on the 80\%
development set. No reference-tree data entered configuration selection. The
selected configuration is then applied to the ten reference trees, whose
predicted descriptors are evaluated for downstream LA estimation under LOOCV.
All observations of the same physical tree are assigned to a single split to
prevent leakage. \textit{Tree-based splits} define folds by individual trees;
\textit{block-based splits} use contiguous orchard blocks. From the 132~trees,
20\% form a held-out test set used only for final evaluation; 80\% support
5-fold cross-validation, and the best model per split and wavelength is
retrained on the full 80\% development set.

\textbf{\textit{LOOCV protocol for LA estimation:}} In each fold $k$, the LA
regressor is fitted on the reference trees other than $k$ and evaluated once on
tree $k$: $g_{\phi_j}^{\mathrm{LiDAR}}$ when
fitted on LiDAR-derived descriptors, $g_{\phi_j}^{\mathrm{MVDesc}}$ when
fitted on MVDesc-Net predictions. Metrics are computed on the pooled held-out predictions. After
evaluation, a deployment regressor is obtained by refitting on all reference
trees.
    
\textbf{\textit{Descriptor validation:}} The three descriptors and their parameterization were fixed on the non-reference training trees prior to any LA evaluation (Section~\ref{sec:task_def}). To assess whether these established descriptors retain leaf-area-predictive properties in the Irriwell dataset, consistent with prior reports in fruit trees and strawberry plants~\cite{sanz2018lidar,saha2022estimation}, each of $\mathit{H}$, $\mathit{PA}$, and $\mathit{VCV}$ is evaluated over the reference trees~$\mathcal{R}$: in-sample $\rho$ and RMSE assess whether a descriptor–LA relationship exists; LOOCV performance assesses predictive power on unseen within-orchard trees and serves as the LiDAR-derived baseline against MVDesc-Net (Section~\ref{sec:baseline}).

View consistency is assessed by the view variability index $\mathit{VVI}$, the coefficient of variation between front- and back-view descriptor values across the reference trees; lower $\mathit{VVI}$ denotes higher consistency.

\subsection{Baselines} 
\label{sec:baseline}
Three baselines are evaluated under the same LOOCV protocol. The \textit{LiDAR descriptor baseline} fits a separate univariate linear regression per descriptor against LA, following established practice~\cite{sanz2018lidar,saha2022estimation}; multivariate calibration is not used given $n = 10$ reference trees. The direct RGB baseline (RGB$\to$LA) uses a frozen ImageNet-pretrained ResNet-18. The extracted image features are reduced to 5\,dimensions. The reduction applies Principal Component Analysis (PCA), and the mapping to LA uses Ridge regression, without descriptor supervision. The \textit{RGB$\to$desc$\to$LA baseline} applies the same univariate LA regression to descriptors predicted by MVDesc-Net with depth omitted, evaluated at both wavelengths. Together, these baselines isolate the contributions of LiDAR geometric structure, cross-modal descriptor supervision, and depth sensing to LA estimation accuracy. Performance is evaluated using MAE, RMSE, and Spearman's rank correlation~$\rho$.

\begin{figure*}[!t]
\vspace{5pt}

    \centering
    \includegraphics[width=\textwidth,height=0.27\textheight,keepaspectratio]{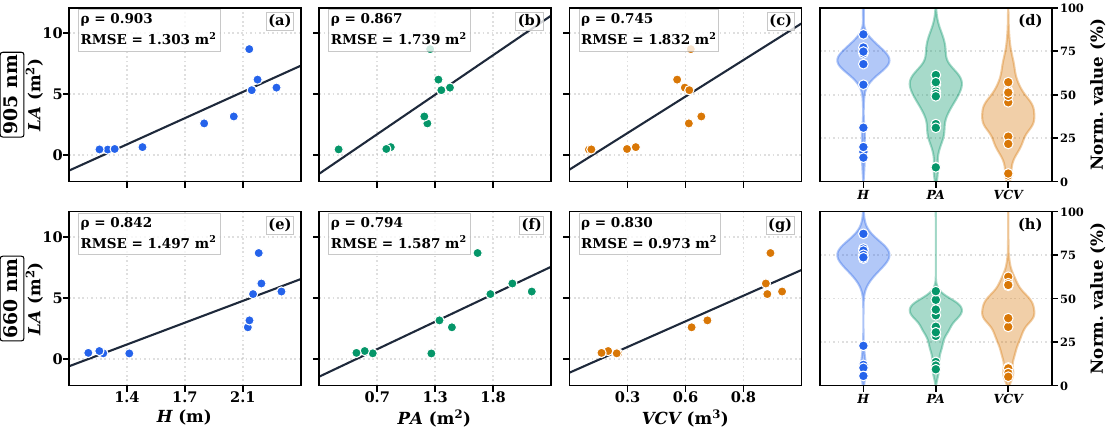}

\caption{LiDAR descriptor--LA relationships and reference-set coverage. Top: 905\,nm; bottom: 660\,nm. (a--c,e--g) Canopy height ($\mathit{H}$), projected canopy area ($\mathit{PA}$), and voxel canopy volume ($\mathit{VCV}$) versus measured LA for ten reference trees; $\rho$ and RMSE are in-sample statistics, not LOOCV estimates. (d,h) Descriptor distributions over 1,284 observations, min-max normalized to 0--100\%, with reference trees overlaid.}
    \label{fig:descriptor_la_analysis}
\end{figure*}
\section{Results}
\label{sec:validation}
\subsection{Geometric Descriptors and Validation} All three established LiDAR-derived descriptors ($\mathit{H}$, $\mathit{PA}$, and $\mathit{VCV}$) exhibited low view variability ($\mathit{VVI}$: $0.033$, $0.180$, and $0.205$, respectively). The scatter plots (Fig.~\ref{fig:descriptor_la_analysis}) show positive
in-sample descriptor–LA relationships across all ten reference trees at both wavelengths. Their LOOCV Spearman rank correlations exceeded $\rho=0.50$ at both wavelengths, providing a descriptive check of their downstream LA utility (\Cref{tab:la_estimation_main}). The ten reference trees broadly cover the descriptor distributions (Fig.~\ref{fig:descriptor_la_analysis}), though not uniformly: $\mathit{H}$ is well covered at both wavelengths, the upper $\mathit{PA}$ tail is sparsely represented, and $\mathit{VCV}$ coverage is weaker at 905\,nm than at 660\,nm.

\begin{table}[!t]
\vspace{5pt}
\centering
\scriptsize
\begin{threeparttable}

\caption{Held-Out Test Performance of MVDesc-Net for
LiDAR-Derived Geometric Descriptor Prediction From RGB-D
on the 132 Non-Reference Trees}

\label{tab:cv_test_performance}
\setlength{\tabcolsep}{4pt}
\begin{tabular}{c c c c c c c}
\toprule
Conf. & Split & Wave & Desc.
  & MAE$^{\downarrow}$
  & RMSE$^{\downarrow}$
  & $\rho^{\uparrow}$ \\
\midrule
\multirow{3}{*}{\textbf{C1}} & \multirow{3}{*}{Tree} & \multirow{3}{*}{905}
& $\mathit{H}$   & 0.103$\pm$0.002 & 0.145$\pm$0.004 & 0.721$\pm$0.009 \\
& & & $\mathit{PA}$  & \textbf{0.106}$\pm$0.002 & \textbf{0.139}$\pm$0.003 & \textbf{0.923}$\pm$0.004 \\
& & & $\mathit{VCV}$ & \textbf{0.042}$\pm$0.003 & \textbf{0.054}$\pm$0.003 & 0.958$\pm$0.004 \\
\midrule
\multirow{3}{*}{\textbf{C1}} & \multirow{3}{*}{Tree} & \multirow{3}{*}{660}
& $\mathit{H}$   & \textbf{0.078}$\pm$0.004 & \textbf{0.108}$\pm$0.005 & 0.778$\pm$0.023 \\
& & & $\mathit{PA}$  & 0.128$\pm$0.023 & 0.158$\pm$0.023 & 0.916$\pm$0.002 \\
& & & $\mathit{VCV}$ & 0.051$\pm$0.006 & 0.066$\pm$0.006 & \textbf{0.959}$\pm$0.002 \\
\midrule
\multirow{3}{*}{C2} & \multirow{3}{*}{Block} & \multirow{3}{*}{905}
& $\mathit{H}$   & 0.105$\pm$0.014 & 0.154$\pm$0.022 & 0.754$\pm$0.031 \\
& & & $\mathit{PA}$  & 0.112$\pm$0.008 & 0.151$\pm$0.011 & 0.921$\pm$0.003 \\
& & & $\mathit{VCV}$ & 0.045$\pm$0.005 & 0.057$\pm$0.005 & 0.946$\pm$0.002 \\
\midrule
\multirow{3}{*}{C3} & \multirow{3}{*}{Block} & \multirow{3}{*}{660}
& $\mathit{H}$   & 0.079$\pm$0.001 & 0.115$\pm$0.003 & \textbf{0.785}$\pm$0.023 \\
& & & $\mathit{PA}$  & 0.130$\pm$0.010 & 0.170$\pm$0.006 & 0.857$\pm$0.016 \\
& & & $\mathit{VCV}$ & 0.043$\pm$0.002 & 0.056$\pm$0.002 & \textbf{0.959}$\pm$0.003\\
\bottomrule
\end{tabular}
\begin{tablenotes}[flushleft]
\scriptsize
\item \textit{Notes.}
Values are mean\,$\pm$\,SD across three random seeds. C1 is the tree-based configuration used for downstream LA evaluation. Desc.\ denotes the geometric descriptor: canopy height ($\mathit{H}$, m), projected canopy area ($\mathit{PA}$, m$^2$), or voxel canopy volume ($\mathit{VCV}$, m$^3$). MAE and RMSE are reported in the corresponding descriptor units. \textbf{Bold} denotes the best result for each descriptor--metric pair.
\end{tablenotes}
\end{threeparttable}
\vspace{8pt}
\end{table}
\begin{table}[!t]
\vspace{5pt}
\centering
\scriptsize
\setlength{\tabcolsep}{3pt}
\begin{threeparttable}
\caption{Downstream LA Estimation Performance Under LOOCV on Ten Reference Trees}
\label{tab:la_estimation_main}
\begin{tabular}{l c c c c c}
\toprule
Method & Wave & Desc. & $\mathrm{MAE}\downarrow$ & $\mathrm{RMSE}\downarrow$ & $\rho\uparrow$ \\
\midrule
RGB$\to$LA\textsuperscript{$\dagger$} & {--} & {--} & 1.503 & 1.823 & 0.697 \\
\midrule
\multirow{3}{*}{LiDAR} & \multirow{3}{*}{660}
  & $\mathit{H}$   & 1.294 & 1.785 & 0.564 \\
& & $\mathit{PA}$  & 1.227 & 1.862 & \textbf{0.794} \\
& & $\mathit{VCV}$ & \textbf{0.889} & \textbf{1.233} & 0.782 \\
\midrule
\multirow{3}{*}{\makecell[l]{RGB$\to$\\desc$\to$LA\textsuperscript{$\S$}}} & \multirow{3}{*}{660}
  & $\mathit{H}$   & 1.323 & 1.730 & 0.624 \\
& & $\mathit{PA}$  & 1.281 & 1.737 & 0.737 \\
& & $\mathit{VCV}$ & 1.070 & 1.349 & 0.794 \\
\midrule
\multirow{3}{*}{MVDesc-Net (ours)} & \multirow{3}{*}{660}
  & $\mathit{H}$   & 1.185 & 1.819 & 0.552 \\
& & $\mathit{PA}$  & \textbf{1.110} & \textbf{1.612} & \textbf{0.794} \\
& &  $\mathit{VCV}$ & 0.969 & 1.310 & 0.818 \\
\midrule
\multirow{3}{*}{LiDAR} & \multirow{3}{*}{905}
  & $\mathit{H}$   & 1.148 & 1.568 & 0.855 \\
& & $\mathit{PA}$  & 1.683 & 2.063 & 0.758 \\
& & $\mathit{VCV}$ & 1.884 & 2.217 & 0.600 \\
\midrule
\multirow{3}{*}{\makecell[l]{RGB$\to$\\desc$\to$LA\textsuperscript{$\S$}}} & \multirow{3}{*}{905}
  & $\mathit{H}$   & \textbf{0.982} & \textbf{1.301} & 0.838 \\
& & $\mathit{PA}$  & 1.436 & 1.840 & \textbf{0.794} \\
& & $\mathit{VCV}$ & 1.665 & 2.071 & 0.640 \\
\midrule
\multirow{3}{*}{MVDesc-Net (ours)} & \multirow{3}{*}{905}
  & $\mathit{H}$   & 1.062 & 1.497 & \textbf{0.891} \\
& & $\mathit{PA}$  & 1.257 & 1.715 & 0.624 \\
& & $\mathit{VCV}$ & 1.387 & 1.789 & \textbf{0.867} \\
\bottomrule
\end{tabular}
\begin{tablenotes}[flushleft]
\scriptsize
\item \textit{Notes.} Desc. denotes the geometric descriptor: canopy height ($\mathit{H}$), projected canopy area ($\mathit{PA}$), or voxel canopy volume ($\mathit{VCV}$). MAE and RMSE are in m$^2$. Direct RGB$\to$LA\textsuperscript{$\dagger$} is deterministic (frozen encoder, PCA, and Ridge regression), without descriptor supervision. \textbf{Bold} marks the best mean per descriptor--metric pair across methods and wavelengths; ties share bold. RGB$\to$desc$\to$LA\textsuperscript{$\S$} and MVDesc-Net use linear LA regression on descriptors predicted from RGB-only and RGB-D inputs, respectively; their results are means across three seeds.

\end{tablenotes}
\end{threeparttable}
\end{table}
\subsection{Descriptor Prediction and Configuration Selection} Under model configuration C1 (RGB-D, 18 views per observation: the center view and the four immediately adjacent views on each side of the acquisition arc, tree-based split), MVDesc-Net achieves test $\rho=0.721$, $0.923$, and $0.958$ at 905\,nm and $0.778$, $0.916$, and $0.959$ at 660\,nm for $\mathit{H}$, $\mathit{PA}$, and $\mathit{VCV}$, respectively (\Cref{tab:cv_test_performance}). At 905\,nm, $\mathit{PA}$ and $\mathit{VCV}$ achieve MAEs of $0.106$\,m$^2$ and $0.042$\,m$^3$, respectively. C1 (\Cref{tab:cv_test_performance}) is used for downstream LA evaluation because its tree-based split matches the downstream LOOCV protocol and it achieves consistent descriptor-prediction performance at both wavelengths. C2 (905\,nm block-based split) and C3 (660\,nm block-based split) use spatially disjoint orchard blocks to assess within-orchard spatial robustness.

\subsection{LA Estimation and Contribution of LiDAR Supervision}
Across the ten reference trees, LiDAR-based LOOCV estimates from $\mathit{H}$, $\mathit{PA}$, and $\mathit{VCV}$ vary within trees. Mean within-tree ranges were $1.320$ and $1.170\,\mathrm{m}^2$ at 905 and 660\,nm, respectively (mean population SD: $0.552$ and $0.495\,\mathrm{m}^2$). The LiDAR descriptor-specific LOOCV RMSEs spanned $1.568$--$2.217\,\mathrm{m}^2$ at 905\,nm and $1.233$--$1.862\,\mathrm{m}^2$ at 660\,nm. Within-tree dispersion measures disagreement among the three estimates; RMSE measures error against measured LA.

\textbf{\textit{At 905\,nm:}} MVDesc-Net yields lower MAE and RMSE than the LiDAR-derived baseline for all three descriptors and higher $\rho$ for $\mathit{H}$ and $\mathit{VCV}$ (\Cref{tab:la_estimation_main}) on downstream\;LA. For $\mathit{H}$, RGB$\to$desc$\to$LA achieves MAE and RMSE of 0.982 and 1.301\,m$^2$ with $\rho = 0.838$, whereas MVDesc-Net achieves the highest $\rho$ ($0.891$). For $\mathit{VCV}$, MVDesc-Net reduces MAE and RMSE relative to LiDAR by $0.50$ and $0.43$\,m$^2$, respectively, compared with smaller reductions for $\mathit{H}$ ($0.09$ and $0.07$\,m$^2$). For $\mathit{PA}$, however, its downstream $\rho=0.624$ is below both RGB$\to$desc$\to$LA ($0.794$) and the direct RGB$\to$LA baseline ($0.697$). Given the small reference set ($n = 10$), these differences should not be interpreted as evidence that predicted descriptors are intrinsically more accurate than their LiDAR targets; the learned predictor may also smooth supervisory descriptor variation, altering downstream LA calibration (Section~VII).

\textbf{\textit{At 660\,nm:}} For $\mathit{VCV}$, LiDAR achieves the lowest MAE ($0.889$\,m$^2$), whereas MVDesc-Net achieves the highest rank correlation at 660\,nm ($\rho=0.818$). For $\mathit{H}$, MVDesc-Net and LiDAR yield comparable correlations ($0.552$ and $0.564$, respectively).

\textbf{\textit{Block-based configurations:}}
Under block-based splitting, the descriptor model is trained and cross-validated on the 132 non-reference trees using contiguous orchard blocks as split units; LA estimation for all configurations uses the same LOOCV protocol on the ten reference trees. As a secondary consistency check (downstream LA $\rho$ only; not tabulated), C2 (905\,nm) yields $\rho=0.879$, $0.758$, and $0.806$, and C3 (660\,nm) yields $\rho=0.600$, $0.782$, and $0.818$ for $\mathit{H}$, $\mathit{PA}$, and $\mathit{VCV}$, respectively. $\mathit{H}$ and $\mathit{VCV}$ remain broadly consistent with C1 ($|\Delta\rho| \leq 0.07$), while $\mathit{PA}$ improves under block-split.

\begin{table}[!t]
\vspace{5pt}
\centering
\setlength{\tabcolsep}{3pt}
\begin{threeparttable}
\caption{Input-Modality and View-Count Ablation for LiDAR-Derived Descriptor Prediction}
\label{tab:ablation_table}
\footnotesize
\begin{tabular}{l c c c c}
\toprule
Variant & Desc. & MAE$\downarrow$ & RMSE$\downarrow$ & $\rho\uparrow$ \\
\midrule
\multirow{3}{*}{\makecell{RGB\\18 views}}
& $\mathit{H}$   & 0.126 $\pm$ 0.019 & 0.168 $\pm$ 0.018 & 0.706 $\pm$ 0.025 \\
& $\mathit{PA}$  & 0.131 $\pm$ 0.026 & 0.165 $\pm$ 0.026 & 0.922 $\pm$ 0.005 \\
& $\mathit{VCV}$ & 0.048 $\pm$ 0.009 & 0.060 $\pm$ 0.009 & \textbf{0.961} $\pm$ 0.002 \\
\midrule
\multirow{3}{*}{\makecell{RGB-D\\40 views}}
& $\mathit{H}$   & 0.104 $\pm$ 0.011 & \textbf{0.144} $\pm$ 0.009 & \textbf{0.730} $\pm$ 0.016 \\
& $\mathit{PA}$  & 0.149 $\pm$ 0.026 & 0.185 $\pm$ 0.031 & 0.892 $\pm$ 0.009 \\
& $\mathit{VCV}$ & 0.079 $\pm$ 0.012 & 0.101 $\pm$ 0.009 & 0.927 $\pm$ 0.010 \\
\midrule
\multirow{3}{*}{\makecell{MVDesc-Net\\18 views}}
& $\mathit{H}$   & \textbf{0.103} $\pm$ 0.002 & 0.145 $\pm$ 0.004 & 0.721 $\pm$ 0.009 \\
& $\mathit{PA}$  & \textbf{0.106} $\pm$ 0.002 & \textbf{0.139} $\pm$ 0.003 & \textbf{0.923} $\pm$ 0.004 \\
& $\mathit{VCV}$ & \textbf{0.042} $\pm$ 0.003 & \textbf{0.054} $\pm$ 0.003 & 0.958 $\pm$ 0.004 \\
\bottomrule
\end{tabular}

\begin{tablenotes}[flushleft]
\scriptsize
\item \textit{Notes.} Held-out 905\,nm tree-split results (mean\,$\pm$\,SD across three seeds), with views equally split between front and back. MVDesc-Net is C1; all variants use LiDAR descriptor supervision. Desc. denotes canopy height ($\mathit{H}$, m), projected canopy area ($\mathit{PA}$, m$^2$), or voxel canopy volume ($\mathit{VCV}$, m$^3$). MAE and RMSE use the corresponding descriptor units. \textbf{Bold} marks the best mean per descriptor--metric pair.
\end{tablenotes}
\end{threeparttable}
\vspace{10pt}
\end{table}
\subsection{Ablation} 
We ablate C1 (RGB-D, gated fusion, 18 views/9 per side, 905\,nm, tree-based split) with respect to input modality and view count (\Cref{tab:ablation_table}). Compared with RGB-only using the same views, adding depth reduces MAE/RMSE for all descriptors, while rank correlation changes only slightly. For $\mathit{VCV}$, RGB-only even yields a slightly higher $\rho$ ($0.961$ vs.\ $0.958$). Increasing RGB-D input from 18 to 40 views does not consistently improve performance. The 18-view configuration performs better for $\mathit{PA}$ and $\mathit{VCV}$, while $\mathit{H}$ remains comparable. We additionally inspect the learned fusion and view-pooling weights. The AMF gate $\alpha$ averages $0.66$ ($\alpha=0.5$ denotes equal RGB--depth weighting). AVP attention weights show no strong front/back positional bias.

\section{Discussion} 
\label{sec:discussion} 
The established descriptors capture complementary aspects of canopy geometry: $\mathit{H}$ represents vertical extent, $\mathit{PA}$ projected canopy area, and $\mathit{VCV}$ three-dimensional volume~\cite{sanz2018lidar,saha2022estimation}. The three descriptors produced consistent LA estimates across the reference trees, and each individually yielded viable LOOCV accuracy, reflecting the complementary yet correlated nature of $\mathit{H}$, $\mathit{PA}$, and $\mathit{VCV}$ as proxies for LA.

\textbf{\textit{Descriptor prediction and depth:}} The controlled ablation at 905\,nm clarifies the contribution of depth (\Cref{tab:ablation_table}). Although rank correlations change only slightly, for $\mathit{VCV}$ RGB-only even yields a marginally higher $\rho$ ($0.961$ vs.\ $0.958$). Furthermore, adding views beyond 18 does not consistently improve descriptor prediction, suggesting diminishing returns from additional viewpoints at this scale.

Additional views might introduce redundancy or occlusion. The mean AMF gate weight $\bar{\alpha}=0.66$ is above the equal-weighting point, reflecting greater average weight assigned to the RGB branch.

\textbf{\textit{Downstream LA estimation:}} At 905\,nm, MVDesc-Net consistently reduces both LA MAE and RMSE relative to the LiDAR-derived baseline for all three descriptors (\Cref{tab:la_estimation_main}). The largest reduction occurs for $\mathit{VCV}$, consistent with its explicitly volumetric representation of canopy structure. For $\mathit{H}$, RGB$\to$desc$\to$LA achieves the lowest absolute error, whereas MVDesc-Net achieves the highest rank correlation. For $\mathit{PA}$, MVDesc-Net improves descriptor-prediction MAE/RMSE over RGB-only while retaining nearly identical descriptor rank correlation, yet its downstream rank correlation is lower ($\rho=0.624$ vs.\ $0.794$). LA rank correlation falls below RGB$\to$desc$\to$LA, indicating that improved descriptor prediction does not necessarily translate directly into improved LA calibration on the ten reference trees. At 660\,nm, LiDAR-derived $\mathit{VCV}$ provides the lowest absolute error, whereas MVDesc-Net $\mathit{VCV}$ provides the highest rank correlation. For $\mathit{H}$, MVDesc-Net and LiDAR show comparable downstream correlations. Because the 660 and 905\,nm data were acquired using different LiDAR sensors, differences between wavelengths cannot be attributed to wavelength alone and may also reflect sensor-specific measurement characteristics.

\textbf{\textit{Role of LiDAR supervision:}} MVDesc-Net can yield lower downstream LA errors than the LiDAR-derived descriptors used as its supervisory targets. This does not imply that its predicted descriptors are more accurate than LiDAR: with only $n=10$ reference trees, differences are sensitive to the calibration set, and the learned predictor may smooth variation in the supervisory descriptors. The principal change is operational: LiDAR provides geometric supervision during training, whereas inference uses RGB-D. Within the studied orchard and sensor setup, this shifts LiDAR from an inference-time sensor to a training-time supervisor while preserving an interpretable geometric intermediate representation. 

\subsection{Limitations} 
This study provides within-orchard evaluation with only $n=10$
defoliated reference trees from a single species, limiting statistical power
and generalization across orchards, cultivars, and phenological stages. The restricted reference set amplifies the influence of individual trees on LOOCV estimates, independently of the descriptor-prediction quality. In addition, global geometric descriptors discard fine-scale canopy structure, LiDAR measurement noise propagates into the supervisory targets, and radiometric information was exploited to a limited extent. $\mathit{VVI}$ assesses view consistency rather than descriptor accuracy. Background clutter may \mbox{further} introduce spurious RGB-D cues. Future work should therefore
evaluate larger and more diverse reference sets and investigate canopy segmentation
and tree-level instance delimitation before feature extraction.

\section{Conclusion} 
This work investigated whether tree-level geometric descriptors
conventionally derived from LiDAR can be learned from multi-view
RGB-D observations, with LiDAR serving as a training-time supervisor,
while preserving descriptor utility for tree-level LA estimation. To support this investigation, we introduced \textbf{Irriwell}, a three-year multimodal apple-orchard dataset combining ground-level RGB-D observations, LiDAR measurements at 660\,nm and 905\,nm, weather and satellite data, and tree-level LA measurements obtained through destructive defoliation.

MVDesc-Net recovers three established geometric descriptors from multi-view RGB-D: canopy height ($\mathit{H}$), projected canopy area ($\mathit{PA}$), and voxel canopy volume ($\mathit{VCV}$), achieving $\rho=0.721$, $0.923$, and $0.958$, respectively, at 905\,nm. The predicted descriptors retained downstream LA utility: $\mathit{H}$- and $\mathit{VCV}$-based estimates exceeded the RGB$\to$LA baseline ($\rho=0.697$), reaching $\rho=0.891$ and $0.867$, respectively, with RMSE below the corresponding LiDAR-derived baselines. For $\mathit{PA}$, downstream correlation remained lower ($\rho=0.624$), consistent with sensitivity of the LOOCV calibration to the small reference set rather than a failure of descriptor prediction. A controlled 18-view ablation further showed that adding depth reduced descriptor-prediction MAE and RMSE for all three descriptors, although rank correlations changed only slightly.

Overall, these within-orchard results provide evidence for cross-modal transfer of LiDAR-derived geometric descriptors to RGB-D while preserving their utility for tree-level LA estimation. Within the studied orchard and sensor configuration, MVDesc-Net positions LiDAR as a training-time supervisor, leaving RGB-D as the sensing modality at deployment while retaining an interpretable link between canopy geometry and LA. Future work should evaluate generalization across orchards, cultivars, phenological stages, and sensor configurations.

\IEEEtriggeratref{5} % arXiv v10: column break before ref. 5 balances the last page

\end{document}